\documentclass[journal,10pt,oneside]{IEEEtran}
\usepackage{cite}
\usepackage{amsmath,amssymb,amsfonts}
\usepackage{graphicx}
\usepackage{booktabs}
\usepackage{textcomp}
\usepackage{microtype}
\usepackage[hidelinks]{hyperref}
\usepackage{stfloats}

\title{MedJev-U: Uncertainty Guided Jev Paradigm for Typed Visual Judgment in Medical Segmentation}
\author{Zhiqin Zhu\textsuperscript{1}, Kaixiang Li\textsuperscript{1}, Guanqiu Qi\textsuperscript{2}, Yu Liu\textsuperscript{3}, Ling Huang\textsuperscript{4}, and Ke Zou\textsuperscript{5}\\[4pt]
{\normalfont\footnotesize
\textsuperscript{1}College of Automation, Chongqing University of Posts and Telecommunications, Chongqing 400065, China\\
\textsuperscript{2}Computer Information Systems Department, State University of New York at Buffalo State, Buffalo, NY 14222, USA\\
\textsuperscript{3}Department of Biomedical Engineering, Hefei University of Technology, Hefei 230009, China\\
\textsuperscript{4}Institute of Clinical Science, Imperial College London, London, UK\\
\textsuperscript{5}Yong Loo Lin School of Medicine, National University of Singapore, Singapore\par}}
\begin{document}
\maketitle
\thispagestyle{plain}
\pagestyle{plain}
\begin{abstract}
In promptable medical image segmentation, different box prompts for the same target can yield several plausible masks. Even the best of these masks may fall short of a predefined quality criterion. Scoring each mask independently overlooks differences among predictions, and a single quality estimate does not specify how likely a mask is to meet the criterion. We propose MedJev-U, which adapts the Jev paradigm to mask selection and quality assessment through uncertainty-guided typed visual judgment. Given a fixed set of masks from the frozen Medical Segment Anything Model (MedSAM), we use disagreement among predictions as a cue to uncertainty. For mask selection (Choice), disagreement-guided pairwise refinement uses signed differences between predictions to pool visual features and update the candidate ranking. A shared quality head combines visual features with candidate-wise disagreement descriptors to estimate a quality distribution for each mask. The estimated Dice coefficient (Score) and the probability of meeting the quality criterion (Noul) jointly determine whether to accept the mask selected by Choice. Across four datasets spanning computed tomography, ultrasound, endoscopy, and optical coherence tomography, MedJev-U improves selected-mask Dice by 1.56--8.16 percentage points over MedSAM's native score selection on identical candidate pools. The full ranking model improves Dice by 1.30--2.21 percentage points over Pointer-only scoring. Adding disagreement descriptors improves qualification AUROC on all four datasets and reduces mean expected calibration error by approximately 11\% for Choice after pairwise refinement and 13\% for Noul. At matched coverage, MedJev-U reduces the proportion of accepted masks that fall below the quality threshold by 0.57--2.55 percentage points compared with a score-only policy.

\end{abstract}
\bstctlcite{TMI:BSTcontrol}
\section{Introduction}
\label{sec:introduction}

\IEEEPARstart{T}{he} Segment Anything Model (SAM)~\cite{kirillov2023sam} established a general-purpose framework for promptable segmentation, which MedSAM~\cite{ma2024medsam} adapted to medical images. Varying the box prompt for a single target can change the predicted boundary~\cite{deng2023samu,zhou2026medsamu}. These differences offer a cue to prediction uncertainty. At inference, however, no reference mask is available to measure the accuracy of each candidate. The model must therefore decide which mask, if any, to return.

\begin{figure}[!t]
  \centering
  \includegraphics[width=\columnwidth]{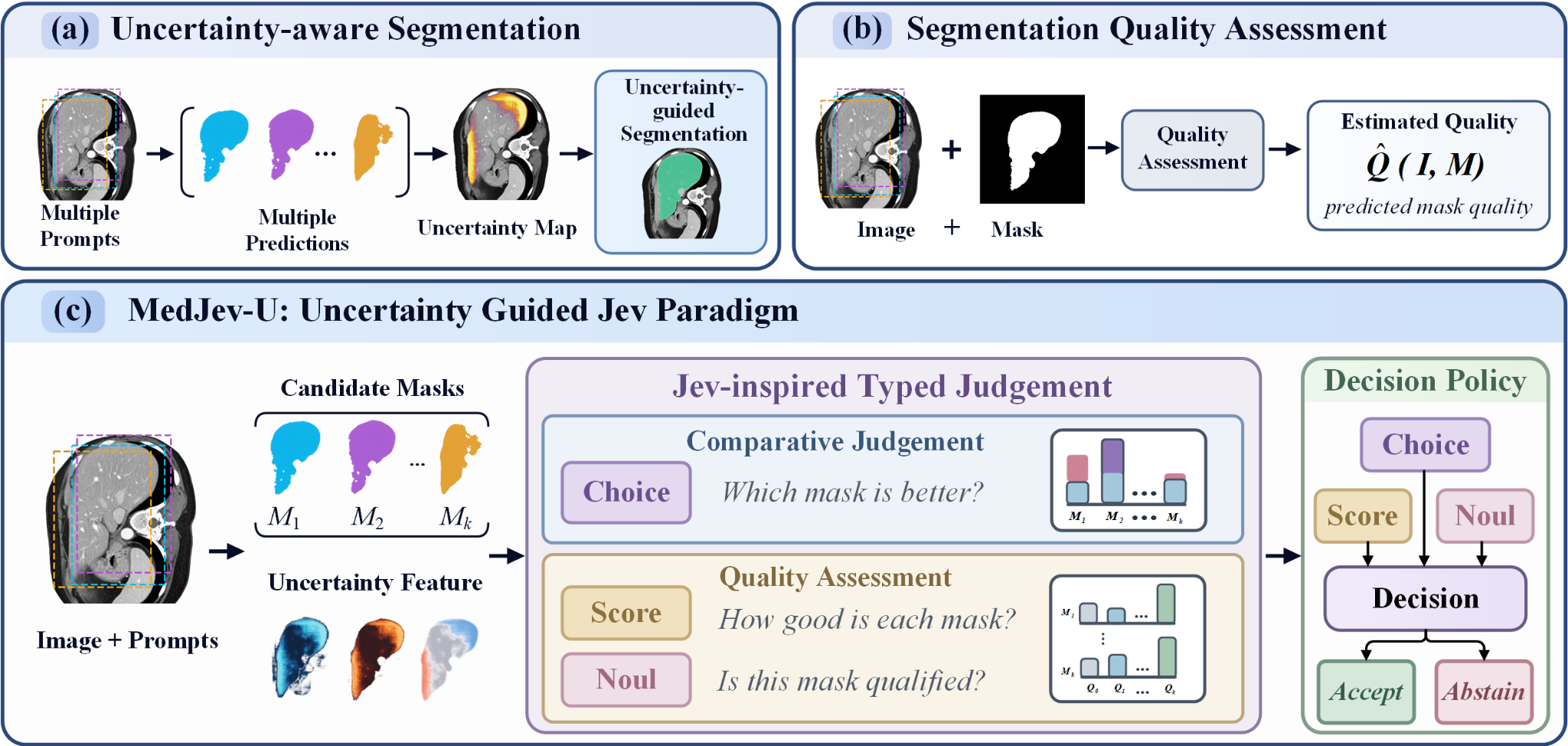}
  \caption{(a) Uncertainty-aware segmentation, (b) segmentation quality assessment, and (c) MedJev-U. MedJev-U uses disagreement among predictions to guide three visual judgments. Choice selects a mask. Its estimated quality (Score) and probability of meeting the quality criterion (Noul) jointly determine acceptance.}
  \label{fig:motivation}
\end{figure}

Multi-prompt methods use this variability to estimate uncertainty~\cite{deng2023samu} and guide prompt refinement~\cite{zhou2026medsamu} (Fig.~\ref{fig:motivation}(a)). Other studies estimate mask quality~\cite{specktor2025segqc} or use predicted quality for mask selection and screening~\cite{senbi2026evanyseg} (Fig.~\ref{fig:motivation}(b)). Selecting a mask requires a relative comparison, whereas accepting it requires an assessment of its absolute quality. Even the most accurate candidate can fall below the required threshold. Moreover, two masks with the same expected Dice can have different probabilities of meeting that threshold.

Jev~\cite{matsui2026jev,typesafejevdocs} evaluates typed questions against a given state and returns structured probabilistic outputs. We use three Jev primitives for mask selection and quality assessment (Fig.~\ref{fig:motivation}(c)). Choice identifies the preferred mask, Score estimates the quality of each mask, and Noul estimates the probability that each mask meets the specified criterion. Adapting Jev to segmentation requires identifying the visual evidence relevant to each judgment.

Disagreement among prompted predictions provides such evidence at two levels. Agreement can help detect segmentation failures~\cite{zenk2025benchmark}, but candidates may share the same error. When two masks differ, the magnitude of the disagreement alone says little about which mask is more accurate. A pairwise comparison can instead use image features from the regions where the predictions differ, taking into account which candidate assigns a higher foreground probability there. For an individual mask, the extent to which its prediction differs from the rest of the pool provides an uncertainty cue that complements its visual features.

We propose MedJev-U, an uncertainty-guided framework for typed visual judgment in medical segmentation. Given a fixed pool of masks from frozen MedSAM, MedJev-U uses shared image features, candidate-specific visual representations, and candidate-wise disagreement descriptors (CDD) to make these judgments. A ranking branch refines the initial candidate preferences through pairwise comparisons. A shared quality head estimates the expected Dice and qualification probability of each mask. The decision policy combines these two estimates for the top-ranked mask to decide whether to return it.

Our contributions are as follows.

(1) We adapt the Jev paradigm to promptable medical segmentation. Our policy uses Choice for comparative mask selection and combines quality estimation (Score) with qualification (Noul) to decide whether to accept the selected mask.

(2) We develop disagreement-guided pairwise refinement (DGPR) for Choice. DGPR uses signed prediction differences to pool visual features, derives antisymmetric preferences for pairs of masks, and weights each preference by mask diversity to refine the initial ranking.

(3) We introduce CDD to quantify how much each prediction differs from the others. A shared quality head combines these descriptors with visual features to predict a distribution over Dice intervals for each candidate. We derive both Score and Noul from this distribution.

\section{Related Work}
\label{sec:related_work}

\subsection{Promptable Segmentation and Typed Visual Judgment}

SAM generates candidate masks and predicts IoU scores for ranking them~\cite{kirillov2023sam}. Medical adaptations of SAM include domain-specific training~\cite{ma2024medsam}, prompt-conditioned adaptation~\cite{wu2025medsa}, and volumetric or temporal context modeling~\cite{chen2024masam}. Here we keep the predictor fixed and examine what differences among its predictions reveal about mask quality.

Jev provides non-generative interfaces for judgments with predefined answer spaces~\cite{typesafejevdocs}. Choice assigns probabilities to alternatives, Score computes a rating from probabilities over ordered levels, and Noul estimates the probability that a given condition holds. Matsui and Takaesu~\cite{matsui2026jev} studied how the probabilities returned by Choice and Noul inform decisions in title and abstract screening. MedJev-U adapts these judgment forms to segmentation masks using visual features and prediction disagreement.

\subsection{Prediction Disagreement and Comparative Mask Ranking}

Model ensembles estimate predictive uncertainty from variability across segmentation predictions~\cite{mehrtash2020calibration}. SAM-U estimates uncertainty by varying box prompts~\cite{deng2023samu}. FNPC-SAM uses uncertainty estimates to correct false-negative and false-positive regions~\cite{yao2024fnpc}, while MedSAM-U uses them for prompt refinement~\cite{zhou2026medsamu}. DiCoP-SAM generates corrective prompts from spatial disagreement between model predictions~\cite{wang2026dicop}. The same spatial differences can guide comparisons among existing masks when the candidate pool is fixed.

CPMC ranks candidate segments using quality estimates from region features and accounts for diversity~\cite{carreira2012cpmc}. Pairwise preferences provide another form of ranking supervision, as in RankNet~\cite{burges2005ranknet}. DSS uses a multimodal large language model to compare pairs of candidates iteratively after an initial heuristic ranking~\cite{yang2026dss}. In DGPR, signed differences between candidate probability maps determine how shared visual features are pooled for each pair. We use this directed visual evidence to refine the initial mask ranking.

\subsection{Segmentation Quality Assessment and Selective Prediction}

\mbox{RCA} estimates segmentation quality for an unlabeled test image using labeled reference images~\cite{valindria2017rca}. Robinson \emph{et al.} learn to predict Dice scores directly~\cite{robinson2018quality}. SegQC derives quality metrics from voxel-level error probabilities~\cite{specktor2025segqc}, and EvanySeg estimates quality from image--mask coherence~\cite{senbi2026evanyseg}. Zenk \emph{et al.}~\cite{zenk2025benchmark} found that pairwise agreement among ensemble predictions helps detect segmentation failures. Sikha \emph{et al.}~\cite{sikha2025uncertainty} use uncertainty maps alongside images and masks to predict segmentation quality. For multiple prompted masks, MedJev-U combines candidate-wise disagreement descriptors with visual features to model the quality of each candidate.

Lennartz and Schultz~\cite{lennartz2026quality} use beta regression to estimate a distribution of Dice scores. From this distribution they derive both the expected Dice and the probability of falling below a failure threshold. In the broader setting of selective prediction, SelectiveNet jointly learns prediction and rejection to optimize the risk--coverage trade-off~\cite{geifman2019selectivenet}. MedJev-U applies selective prediction to a pool of masks, using pairwise comparisons to select one mask and its estimated quality distribution to decide whether to return it.

\section{Method}
\label{sec:method}
\begin{figure*}[t]
  \centering
  \includegraphics[width=\textwidth]{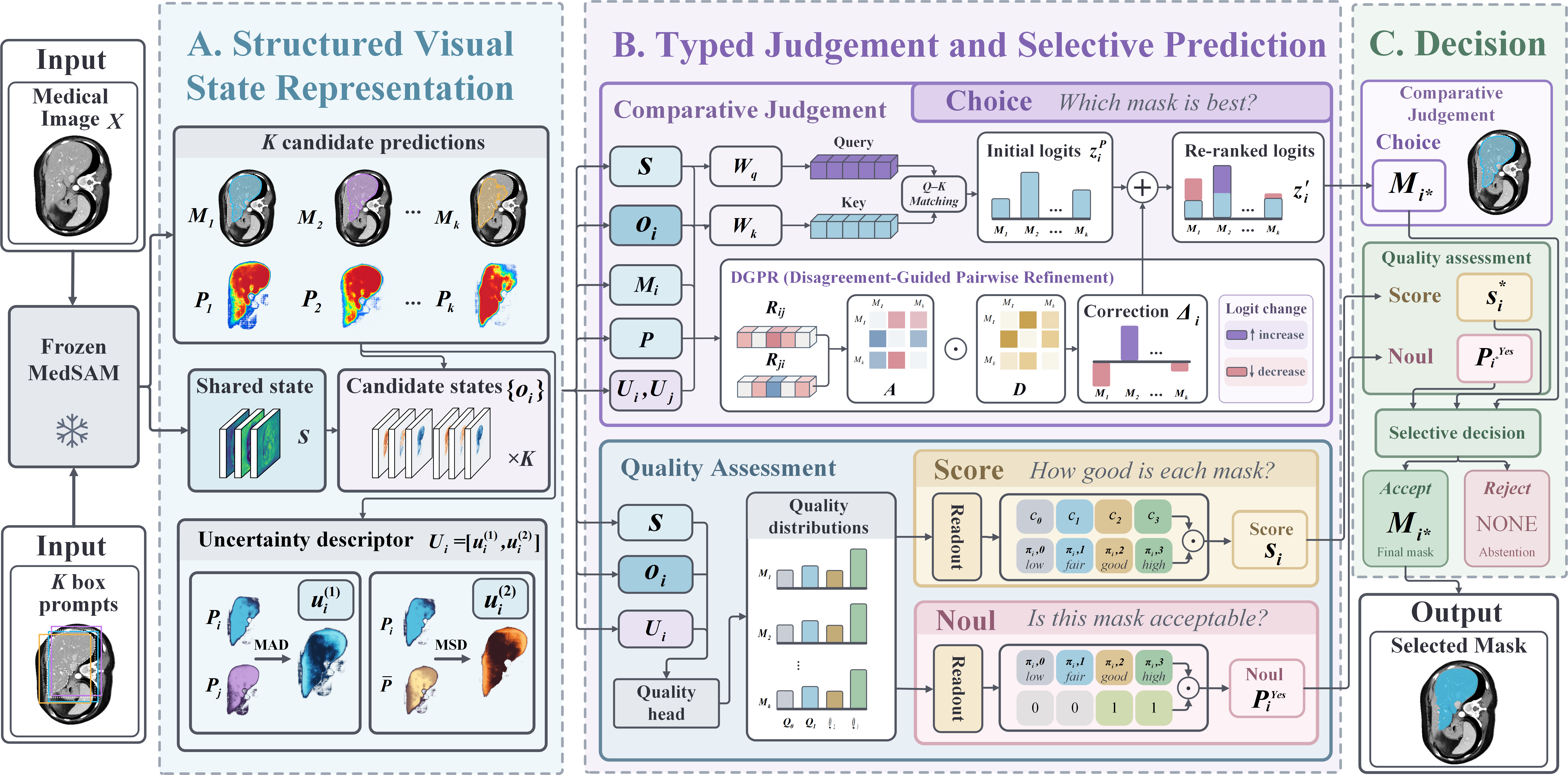}
  \caption{Overview of MedJev-U.
(A) Structured visual state representation.
Frozen MedSAM generates a candidate mask for each
box prompt. Image features and candidate predictions
provide shared and candidate-specific visual states
and candidate-wise disagreement descriptors.
(B) Uncertainty guided typed visual judgment.
Disagreement-guided pairwise refinement (DGPR)
refines the candidate ranking for Choice, while a
shared quality head predicts a quality distribution
from which Score and Noul are derived.
(C) Decision. Choice selects a candidate, and
Score and Noul jointly determine its acceptance.}
  \label{fig:framework}
\end{figure*}

\subsection{Overview and Problem Formulation}
\label{sec:overview}
Given a medical image $X$ and $K\geq2$ box prompts
$\mathcal B=\{B_i\}_{i=1}^K$ for the same target,
a frozen segmentation foundation model produces candidate
probability maps $\mathcal P=\{P_i\}_{i=1}^K$ and binary masks
$\mathcal M=\{M_i\}_{i=1}^K$. We seek to select the most accurate candidate and decide whether
its quality warrants acceptance. Let $Y$ denote the
reference mask used for training or evaluation,
$t_i=\operatorname{Dice}(M_i,Y)$ the reference Dice of candidate
$i$, and $i^*$ the selected index before acceptance.
With $t_{\max}=\max_i t_i$, the selected mask's Dice-based error is
\begin{equation}
1-t_{i^*}=(t_{\max}-t_{i^*})+(1-t_{\max}).
\label{eq:failure_decomposition}
\end{equation}
The first term measures selection regret. The second is the error
that remains even if we select the best mask in the pool. The action space
for selection with abstention is
\begin{equation}
\mathcal A=\{M_1,\ldots,M_K,\mathrm{NONE}\},
\label{eq:action_space}
\end{equation}
where $\widehat Y\in\mathcal A$ is the output and $\mathrm{NONE}$
denotes abstention, a separate outcome from predicting an empty mask.

Choice assigns a preference probability to each candidate.
Score estimates its reference Dice $t_i$, and Noul estimates the
probability that $t_i\geq\gamma$, where $\gamma$ is a predefined
quality threshold.

As shown in Fig.~\ref{fig:framework}, MedJev-U
constructs visual states and candidate-wise disagreement
descriptors (CDD) from frozen MedSAM~\cite{ma2024medsam}.
These representations support uncertainty guided typed
visual judgment through comparative mask selection
(Choice) and quality assessment (Score and Noul).
The three judgments jointly inform the final decision
on mask selection and acceptance.

\subsection{Visual State Construction and Representation}
\label{sec:visual_state}
\noindent\textbf{Prompted mask hypotheses.}
The frozen MedSAM image encoder processes each input image
once to obtain a shared feature map
$F\in\mathbb R^{256\times64\times64}$.
Conditioned on $F$ and each box prompt $B_i$, the mask
decoder produces one low-resolution logit map
$L_i\in\mathbb R^{256\times256}$ and a native mask-quality
prediction. We define the candidate probability map as
$P_i=\sigma(L_i)$, where $\sigma$ is the element-wise sigmoid.
For direct mask decoding, we resize $P_i$ to the original image
resolution and retain pixels with probabilities greater than $0.5$
to form $M_i$. Sec.~\ref{sec:experimental_setup} describes the
dataset-specific protocol. The candidate pool remains fixed throughout the decision process.

\noindent\textbf{Shared and candidate-specific visual states.}
Global average pooling of $F$ yields a 256-dimensional
image descriptor. For candidate $i$, we average-pool
$P_i$ to the $64\times64$ feature grid and use the resulting
probabilities to weight the spatial aggregation of $F$.
We concatenate this visual descriptor with eight attributes comprising
four normalized box coordinates, the native
mask-quality prediction, the binary mask area ratio, and
the mean and standard deviation of $L_i$.
The 256-dimensional global descriptor and 264-dimensional
candidate descriptors are standardized using training-set
statistics and mapped through separate lightweight visual
adapters to $s\in\mathbb R^{128}$ and
$o_i\in\mathbb R^{128}$, respectively.
Thus $s$ represents the shared image context, whereas $o_i$ encodes
candidate-specific visual and prompt information.

\noindent\textbf{Candidate-wise disagreement descriptor.}
We complement $o_i$ with a candidate-wise disagreement descriptor (CDD)
computed from low-resolution probability maps. On the probability-map
grid $\mathcal G_P$, we use the foreground union
\mbox{$\Omega=\{x\in\mathcal G_P:\max_j P_j(x)\geq0.5\}$}
to limit the contribution of background pixels. If the union is
empty, we use the full grid as $\Omega$.
With \mbox{$\bar P(x)=K^{-1}\sum_{j=1}^{K}P_j(x)$} denoting the mean
prediction, we define the two components of CDD as
\begin{gather}
u_i^{(1)}=\frac{\sum_{j\ne i}\sum_{x\in\Omega}
|P_i(x)-P_j(x)|}{(K-1)|\Omega|},
\label{eq:cdd}\\
u_i^{(2)}=\frac{1}{|\Omega|}\sum_{x\in\Omega}
\left(P_i(x)-\bar P(x)\right)^2.
\label{eq:cdd_msd}
\end{gather}
The first measures the mean absolute difference between $P_i$ and
the other predictions. The second measures its mean squared deviation
from $\bar P$. We standardize the two values using training-set
statistics to obtain $U_i\in\mathbb R^2$. Both summarize the extent
of disagreement within $\Omega$. Pairwise refinement also
accounts for where the predictions differ and in which direction.

\subsection{Disagreement-Guided Pairwise Refinement}
\label{sec:pairwise_refinement}

\begin{figure}[!t]
  \centering
  \includegraphics[width=\columnwidth]{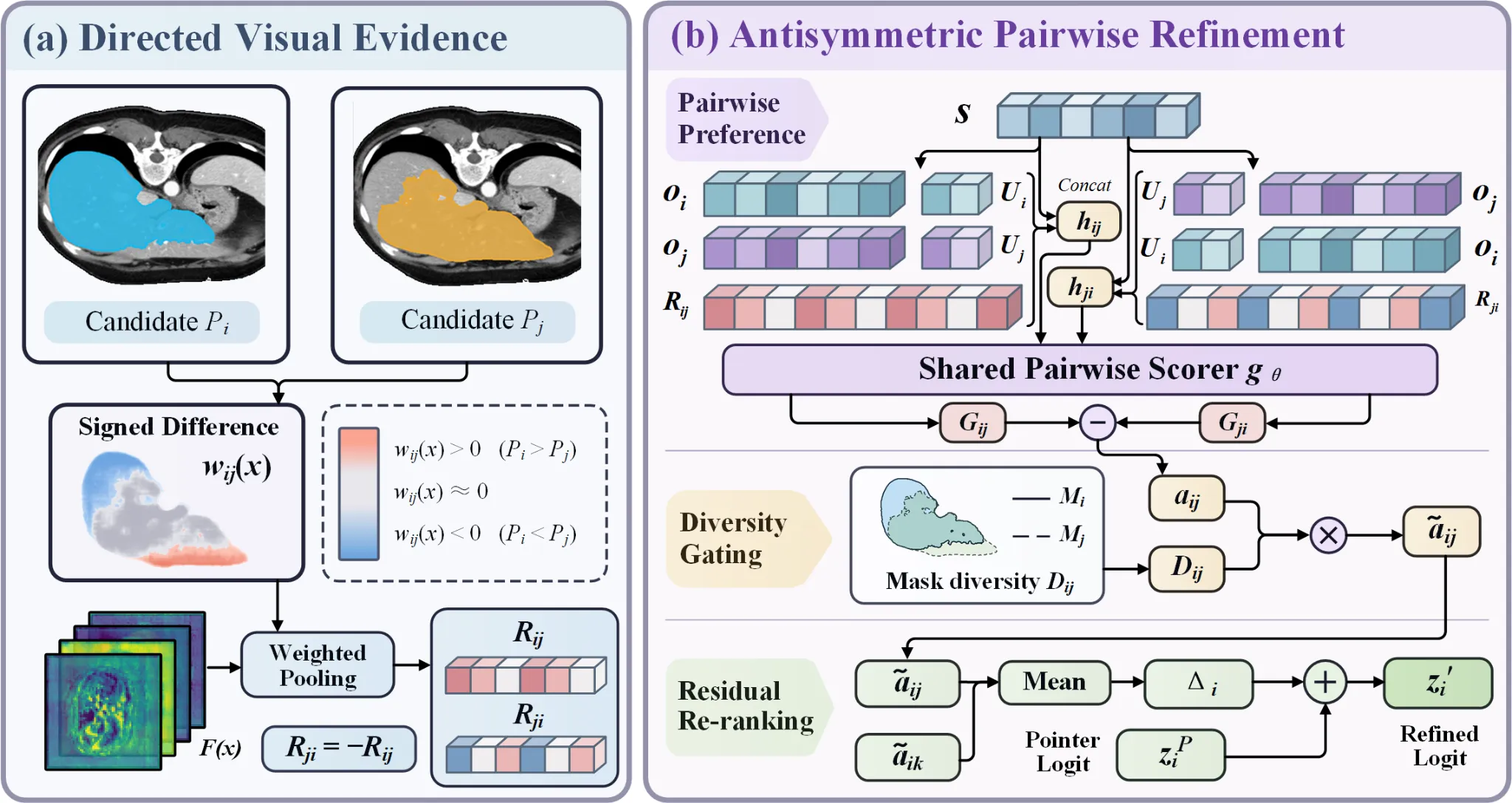}
  \caption{Disagreement-guided pairwise refinement (DGPR). (a) Directed visual evidence is obtained by pooling shared visual features with signed prediction differences, foreground support, and absolute-weight normalization. (b) A shared scorer evaluates both orders of each candidate pair. The difference between the two scores gives an antisymmetric preference, which is weighted by mask diversity and averaged over competing masks to correct the initial Pointer logits.}
  \label{fig:dgpr}
\end{figure}

\noindent\textbf{From independent scoring to comparative judgment.}
The initial Pointer matches the shared visual state $s$
against each candidate state $o_i$, with query $q=W_qs$,
key $k_i=W_ko_i$, and preference logit
$z_i^P=q^\top k_i/\sqrt{d}$, where
$q,k_i\in\mathbb R^d$ and $d=64$ in our implementation.
For a fixed $s$, the Pointer scores each $o_i$ independently.
DGPR compares pairs of candidates using their visual states, CDD,
and directed visual evidence. It weights the resulting preferences
by mask diversity and aggregates them into corrections to the
Pointer logits (Fig.~\ref{fig:dgpr}). The Pointer remains frozen
during refinement training.

\noindent\textbf{Directed visual evidence from prediction disagreement.}
As illustrated in Fig.~\ref{fig:dgpr}(a), we use signed
spatial differences between candidate predictions to guide
the aggregation of shared visual features.
Let $\mathcal G_F$ denote the $64\times64$ spatial grid of $F$.
We set $\widetilde P_i=\operatorname{AvgPool}_{64\times64}(P_i)$
and $r=\operatorname{AvgPool}_{64\times64}(\mathbf{1}_{\Omega})$,
where $\mathbf{1}_{\Omega}$ is the indicator of the support
region defined in Sec.~\ref{sec:visual_state}, and pooling maps
both inputs to $\mathcal G_F$.
For an ordered pair $(i,j)$, we define the signed
disagreement weight as
$w_{ij}(x)=r(x)[\widetilde P_i(x)-\widetilde P_j(x)]$,
with $r(x)$ providing soft foreground support
(or full support when the foreground union is empty).
Let $Z_{ij}=\sum_{x\in\mathcal G_F}|w_{ij}(x)|$ denote the
total absolute weight. The directed pairwise visual evidence is
\begin{equation}
R_{ij}=\frac{1}{\max\{Z_{ij},\epsilon\}}
\sum_{x\in\mathcal G_F}w_{ij}(x)F(x),
\label{eq:pairwise_evidence}
\end{equation}
where $F(x)\in\mathbb R^{256}$ is the feature vector at
$x\in\mathcal G_F$ and $\epsilon>0$ ensures numerical stability.
Where $r(x)>0$, the sign of each weight indicates which candidate
assigns the higher foreground probability. Normalizing by the total
absolute weight limits the effect of disagreement magnitude on the
scale of $R_{ij}\in\mathbb R^{256}$. Swapping the candidates reverses
the signs of the weights and leaves the denominator unchanged.
Hence $R_{ji}=-R_{ij}$, and $R_{ij}=0$ when the maps coincide.

\noindent\textbf{Antisymmetric pairwise preference.}
As shown in Fig.~\ref{fig:dgpr}(b), we concatenate the shared
visual state, candidate-specific states, CDD features, and directed
pairwise visual evidence into 644-dimensional representations
for the two candidate orders,
\begin{gather}
h_{ij}=[s,o_i,o_j,U_i,U_j,R_{ij}],
\label{eq:ordered_pair_representation}\\
h_{ji}=[s,o_j,o_i,U_j,U_i,-R_{ij}].
\label{eq:reverse_pair_representation}
\end{gather}
A lightweight scorer $g_\theta$, shared across all
ordered candidate pairs, evaluates both representations. We define
\begin{equation}
G_{ij}=g_\theta(h_{ij}),\quad a_{ij}=G_{ij}-G_{ji},\quad i\ne j.
\label{eq:pairwise_preference}
\end{equation}
By construction, reversing the order of a pair gives $a_{ji}=-a_{ij}$.
We set $a_{ii}=0$, forming an antisymmetric preference
matrix \mbox{$A=[a_{ij}]\in\mathbb R^{K\times K}$}.
We learn these preferences indirectly by supervising the refined logits.

\noindent\textbf{Diversity-gated residual re-ranking.}
To downweight comparisons between nearly identical masks,
we define a symmetric diversity matrix $D$ with
$D_{ij}=1-\operatorname{Dice}(M_i,M_j)\in[0,1]$,
where Dice measures overlap between two predicted masks.
We gate the pairwise preferences through element-wise
multiplication, $\widetilde A=A\odot D$, with
$\widetilde a_{ij}=a_{ij}D_{ij}$.
Averaging the gated preferences against all other
candidates yields a residual correction to the
initial Pointer logit as follows.
\begin{equation}
\Delta_i=\frac{1}{K-1}\sum_{j\ne i}\widetilde a_{ij},\qquad
z_i'=z_i^P+\Delta_i.
\label{eq:refined_choice}
\end{equation}
Since $D=D^\top$ and $A=-A^\top$, the gated preferences
remain antisymmetric, yielding $\sum_i\Delta_i=0$
and preserving the mean of the initial logits.
Shared scoring, symmetric diversity gating, and order-independent
candidate-set statistics and aggregation make the refined DGPR logits
permutation equivariant.
Zero-initializing the scorer's final layer ensures
$z_i'=z_i^P$ at the start of refinement training.
The Choice distribution is \mbox{$\boldsymbol p^{\mathrm{Choice}}=\operatorname{softmax}(\boldsymbol z')$}, where
$\boldsymbol z'=(z_1',\ldots,z_K')^\top$.

\subsection{Uncertainty-Informed Quality Judgment}
\label{sec:quality_judgment}

\noindent\textbf{Candidate quality distribution.}
A shared quality head $f_Q$ uses the visual states and disagreement
descriptor to predict a discrete distribution over Dice intervals.
For candidate $i$, this distribution is
\begin{equation}
\boldsymbol\pi_i=\operatorname{softmax}
\left(f_Q([s,o_i,U_i])\right).
\label{eq:quality_distribution}
\end{equation}
Here $\boldsymbol\pi_i\in[0,1]^4$ and
$\sum_{b=0}^{3}\pi_{i,b}=1$.
The four quality intervals $\mathcal I_b$ ($b=0,1,2,3$) are
$[0,0.70)$, $[0.70,0.85)$, $[0.85,0.93)$, and $[0.93,1]$,
respectively. Each $\pi_{i,b}$ estimates the probability that
$t_i\in\mathcal I_b$. The quality threshold $\gamma=0.85$
coincides with the boundary between $\mathcal I_1$ and
$\mathcal I_2$.

\noindent\textbf{Score and Noul.}
Let $c_b$ denote the mean Dice of training candidates
in quality category $b$. We define
\begin{equation}
S_i=\sum_{b=0}^{3}c_b\pi_{i,b},\qquad
p_i^{\mathrm{yes}}=\pi_{i,2}+\pi_{i,3}.
\label{eq:quality_readouts}
\end{equation}
Score $S_i$ provides a bin-based approximation of the
candidate's expected Dice, whereas the Noul readout
$p_i^{\mathrm{yes}}$ represents the predicted probability
of satisfying the prespecified criterion $t_i\geq\gamma$.
Score depends on the allocation of probability across all four bins.
Noul depends only on the total probability in the two qualifying bins.

\subsection{Selective Decision and Learning Objectives}
\label{sec:selective_decision}

\noindent\textbf{Selection-conditioned acceptance.}
Let $\rho_i$ denote the final candidate-ranking score, with
$\rho_i=z_i'$ in the standard DGPR formulation.
Dataset-specific ranking configurations are described in
Sec.~\ref{sec:experimental_setup}.
Choice selects an index
$i^*\in\operatorname*{arg\,max}_{1\leq i\leq K}\rho_i$.
We combine the corresponding Score and Noul readouts into
a joint acceptance score
$J_{i^*}=S_{i^*}+p_{i^*}^{\mathrm{yes}}$.
The final output is defined as
\begin{equation}
\widehat Y=
\begin{cases}
M_{i^*},&J_{i^*}\geq\tau_J,\\
\mathrm{NONE},&J_{i^*}<\tau_J,
\end{cases}
\label{eq:selective_output}
\end{equation}
where $\tau_J=1.35$, the sum of the reference thresholds
for Score ($0.85$) and Noul ($0.5$).
A higher value of either readout can offset a lower value of the other.
An accepted mask is returned unchanged.

\noindent\textbf{Training supervision.}
For training sample $n$, let
$t_i^{(n)}=\operatorname{Dice}(M_i^{(n)},Y^{(n)})$
denote the reference Dice of candidate $i$, and
$i_{\mathrm{ora}}^{(n)}\in
\operatorname*{arg\,max}_{1\leq i\leq K}t_i^{(n)}$
an index attaining the maximum reference Dice.
The visual adapters and initial Pointer are trained
using cross-entropy against $i_{\mathrm{ora}}^{(n)}$.
DGPR is supervised by a Dice-gap-weighted ranking loss.
Let $\mathcal T$ be a minibatch of $N=|\mathcal T|$ samples,
$\mathcal E=\{(i,j):1\leq i<j\leq K\}$ the set of unordered
candidate pairs represented once, and
$\delta_{ij}^{(n)}=t_i^{(n)}-t_j^{(n)}$ the reference Dice gap.
Let $d_{ij}^{(n)}=z_i^{\prime(n)}-z_j^{\prime(n)}$ denote the
refined logit gap. The pairwise loss is
\begin{equation}
\ell_{ij}^{(n)}=\operatorname{softplus}\bigl(-\operatorname{sgn}(\delta_{ij}^{(n)})d_{ij}^{(n)}\bigr).
\label{eq:pair_rank_term}
\end{equation}
With total weight $Z=\sum_{n\in\mathcal T}\sum_{(i,j)\in\mathcal E}|\delta_{ij}^{(n)}|$,
the normalized ranking loss is
\begin{equation}
\mathcal L_{\mathrm{rank}}=\frac{1}{\max\{Z,\epsilon\}}
\sum_{n\in\mathcal T}\sum_{(i,j)\in\mathcal E}
|\delta_{ij}^{(n)}|\ell_{ij}^{(n)}.
\label{eq:ranking_loss}
\end{equation}
Here $\operatorname{softplus}(v)=\log(1+\exp(v))$ and
$\epsilon>0$ is a numerical stabilizer.
Larger Dice gaps give a pair more weight. Tied pairs contribute
nothing, so the ranking loss is zero if all pairs in the minibatch tie.
The overall DGPR objective is
\begin{equation}
\mathcal L_{\mathrm{DGPR}}=\mathcal L_{\mathrm{rank}}
+\lambda_{\mathrm{ch}}\mathcal L_{\mathrm{CE}}^{\mathrm{choice}}
+\lambda_{\mathrm{res}}\mathcal L_{\mathrm{res}},
\label{eq:dgpr_loss}
\end{equation}
where $\mathcal L_{\mathrm{CE}}^{\mathrm{choice}}$
denotes the cross-entropy of the refined Choice distribution against
the optimal candidate label, and $\mathcal L_{\mathrm{res}}$ is the mean
squared residual correction,
\begin{equation}
\mathcal L_{\mathrm{res}}=\frac{1}{NK}\sum_{n\in\mathcal T}\sum_{i=1}^{K}
(\Delta_i^{(n)})^2.
\label{eq:residual_loss}
\end{equation}
For the quality head, let $b_i^{(n)}$ be the unique
quality-bin label such that $t_i^{(n)}\in\mathcal I_{b_i^{(n)}}$.
Its training objective is
\begin{equation}
\mathcal L_Q=-\frac{1}{NK}\sum_{n\in\mathcal T}\sum_{i=1}^{K}
\log\pi_{i,b_i^{(n)}}^{(n)}.
\label{eq:quality_loss}
\end{equation}

\noindent\textbf{Stage-wise optimization.}
MedSAM remains frozen throughout training.
We first train the visual adapters and Pointer, then freeze them
and train the quality head. In the final stage of standard DGPR
training, we update only the pairwise scorer. Once the image,
prompts, and candidate predictions are available, the decision
modules require no reference masks at inference. We describe
prompt construction and dataset-specific settings in
Sec.~\ref{sec:experimental_setup}.

\section{Experiments}
\label{sec:experiments}
\setlength{\textfloatsep}{12pt plus 2pt minus 2pt}
\setlength{\dbltextfloatsep}{12pt plus 2pt minus 2pt}
\setlength{\dblfloatsep}{8pt plus 2pt minus 2pt}
\setlength{\intextsep}{9pt plus 2pt minus 2pt}

\subsection{Experimental Setup}
\label{sec:experimental_setup}

\begin{table*}[!t]
\centering
\caption{Segmentation performance on the four test sets. Dice is reported as a percentage and HD95 in original-image pixels. All methods use the same three box prompts for a given sample. The final three methods share the MedSAM candidate masks. Dice and HD95 are macro-averaged by case for Synapse and by patient for OIMHS, and averaged by image for BUSI and Kvasir-SEG. Best results per column are in \textbf{bold}.}
\label{tab:overall_segmentation}
\small
\setlength{\tabcolsep}{3.6pt}
\renewcommand{\arraystretch}{1.05}
\begin{tabular*}{\textwidth}{@{\extracolsep{\fill}}lcccccccc@{}}
\toprule
& \multicolumn{2}{c}{\textbf{Synapse (CT)}} & \multicolumn{2}{c}{\textbf{BUSI (US)}} & \multicolumn{2}{c}{\textbf{Kvasir-SEG (Endo.)}} & \multicolumn{2}{c}{\textbf{OIMHS (OCT)}} \\
\cmidrule(lr){2-3}\cmidrule(lr){4-5}\cmidrule(lr){6-7}\cmidrule(lr){8-9}
\textbf{Method} & Dice $\uparrow$ & HD95 $\downarrow$ & Dice $\uparrow$ & HD95 $\downarrow$ & Dice $\uparrow$ & HD95 $\downarrow$ & Dice $\uparrow$ & HD95 $\downarrow$ \\
\midrule
\multicolumn{9}{@{}l}{\textit{A. Cross-framework comparisons}} \\
\addlinespace[1.5pt]
SAM-U & 81.78 & 30.27 & 80.46 & 33.83 & 82.45 & 53.75 & 79.65 & 17.98 \\
SAM-HQ (ViT-B) & 81.87 & 29.38 & 78.17 & 30.46 & 86.79 & 48.46 & 74.73 & 24.19 \\
SAM 2.1 (Hiera B+) & 85.93 & 19.70 & 86.14 & 24.90 & 85.94 & 44.84 & 80.57 & 13.35 \\
SAM-Med2D (ViT-B) & 76.14 & 32.07 & 84.20 & 24.76 & 76.43 & 74.74 & 59.27 & 31.86 \\
SAM (ViT-B) + Native Score & 84.61 & 22.46 & 82.50 & 29.47 & 83.47 & 53.50 & 80.48 & 17.85 \\
\midrule
\multicolumn{9}{@{}l}{\textit{B. Shared MedSAM candidate comparisons}} \\
\addlinespace[1.5pt]
MedSAM + Native Score & 79.62 & 23.33 & 87.24 & 18.62 & 89.60 & 36.91 & 81.95 & 11.64 \\
MedSAM + UGMP & 79.73 & 42.08 & 88.57 & 17.19 & 91.60 & 33.48 & 82.75 & 11.27 \\
\textbf{MedJev-U (Ours)} & \textbf{87.78} & \textbf{16.94} & \textbf{90.80} & \textbf{16.94} & \textbf{92.41} & \textbf{31.85} & \textbf{83.51} & \textbf{10.18} \\
\bottomrule
\end{tabular*}
\end{table*}

\begin{figure*}[!b]
\centering
\begin{minipage}[t]{0.49\textwidth}
    \centering
    \includegraphics[width=0.97\linewidth]{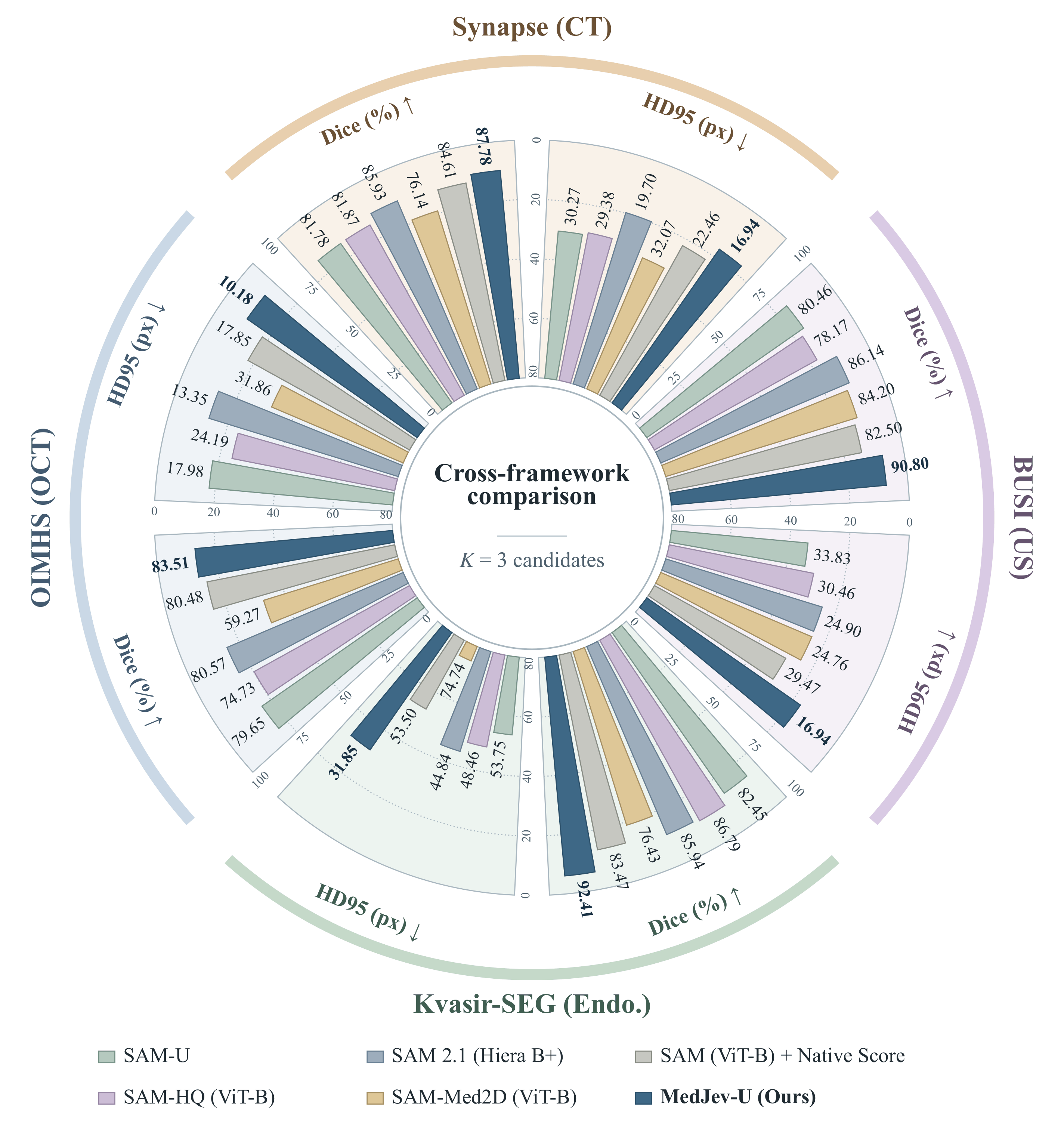}
    \par (a)
\end{minipage}\hfill
\begin{minipage}[t]{0.49\textwidth}
    \centering
    \includegraphics[width=0.97\linewidth]{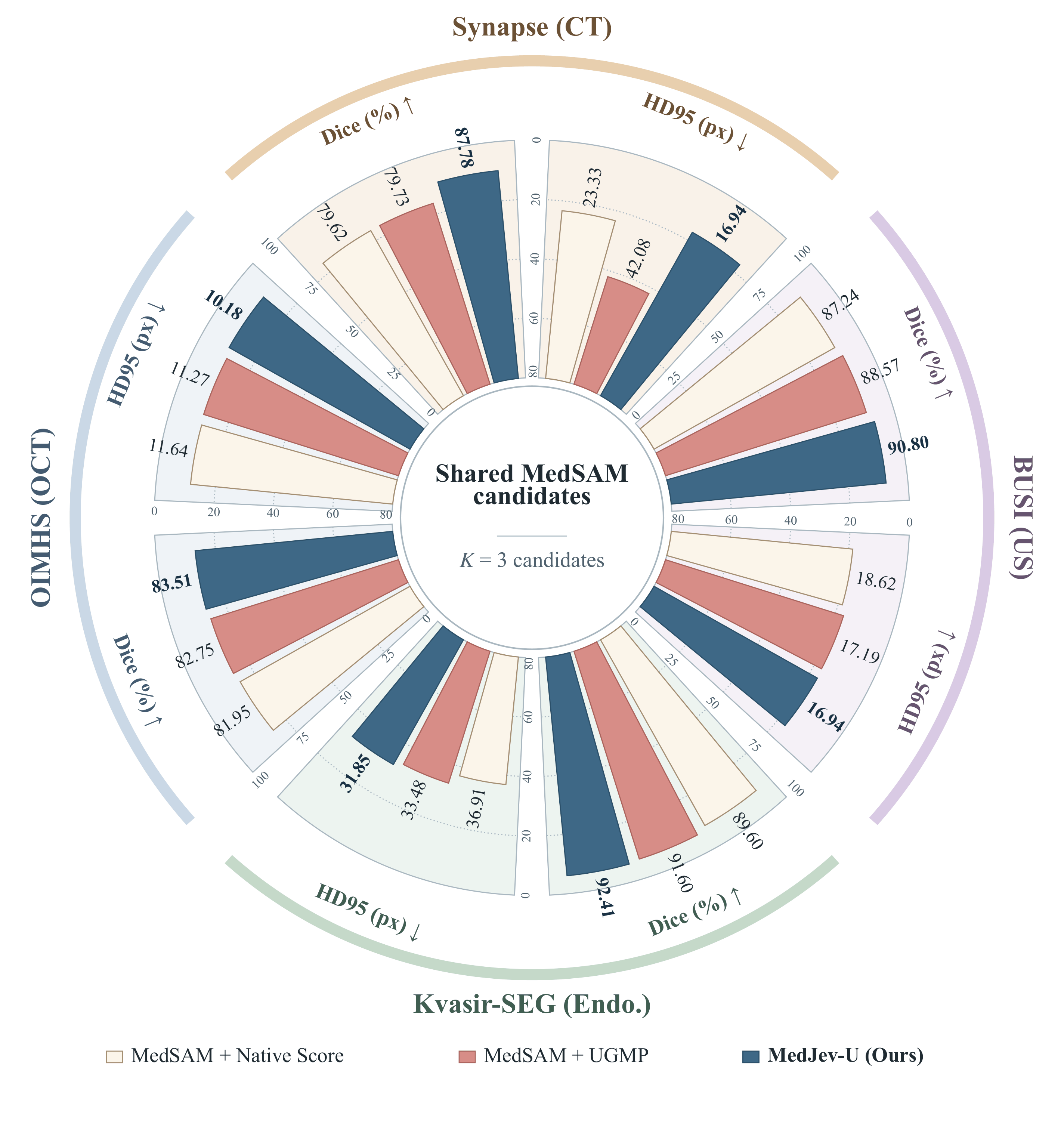}
    \par (b)
\end{minipage}
\caption{Segmentation performance across four datasets. (a) Cross-framework comparisons. (b) Comparisons using shared MedSAM candidates. Longer bars indicate higher Dice (\%) or lower HD95 (pixels). The HD95 axes are reversed.}
\label{fig:radar_comparison}
\end{figure*}

\noindent\textit{Datasets and evaluation.}
We evaluate MedJev-U on four medical image segmentation datasets spanning
computed tomography (CT), ultrasound, endoscopy, and optical coherence
tomography (OCT).

\par\noindent\hspace*{1.5em}\textit{Synapse.}
Synapse \cite{synapse2015btcv} provides 30 abdominal CT scans with multi-organ
annotations. We focus on liver segmentation and retain axial slices containing
the liver. The scans are split at the patient level into 14 training, 4
validation, and 12 test cases, yielding 656, 255, and 631 slices, respectively.
CT intensities are normalized to $[0,1]$.

\par\noindent\hspace*{1.5em}\textit{BUSI.}
BUSI \cite{aldhabyani2020busi} provides breast ultrasound images with lesion
annotations. We use a curated subset of 627 images covering benign and
malignant lesions, divided into 439 training, 63 validation, and 125 test
images. The split is stratified by lesion type.

\par\noindent\hspace*{1.5em}\textit{Kvasir-SEG.}
Kvasir-SEG \cite{jha2020kvasirseg} comprises 1,000 endoscopic images with
pixel-level polyp annotations. We use 700 images for training, 100 for
validation, and 200 for testing, with stratification based on the
sessile-polyp subgroup.

\par\noindent\hspace*{1.5em}\textit{OIMHS.}
OIMHS~\cite{ye2023oimhs} provides OCT B-scans with annotations of retinal
structures and lesions. We focus on macular hole segmentation and retain
only slices that contain a macular hole. The dataset is split at the patient level
into 80 training, 11 validation, and 28 test patients, yielding 670, 137,
and 247 slices, respectively.

We report Dice (\%) and the 95th-percentile Hausdorff distance (HD95,
in original-image pixels). Results are macro-averaged by patient for
Synapse and OIMHS and averaged by image for BUSI and Kvasir-SEG. We compute
both segmentation metrics before rejection. For the selected masks, we
report the mean absolute error (MAE) between predicted and reference
Dice. We use the area under the receiver operating characteristic curve
(AUROC) to assess how well the predicted qualification probability
distinguishes masks with Dice $\geq 0.85$ from those below this threshold.

\noindent\textit{Experimental protocol.}
All compared methods receive the same three annotation-derived box prompts
for each test sample. For Synapse, BUSI, and Kvasir-SEG, each side of the
tight reference box is randomly expanded by 0--8 pixels, followed by
random translations of up to 24 pixels along each image axis. For OIMHS,
we use the tight reference box and its concentric expansions by 4 and 8
pixels. MedSAM inputs are resized to $1024\times1024$, and predicted
probability maps are restored to the original image resolution and
binarized using a probability threshold of 0.5. All MedSAM-based methods use the same candidate pool.

\noindent\textit{Implementation details.}
We cache features from frozen MedSAM ViT-B~\cite{ma2024medsam} and train
the judgment modules separately for each dataset. We train the visual
adapters and Pointer first, followed by the quality head and then DGPR,
freezing previously trained modules at each stage. We use AdamW with
a learning rate of 0.001 and a weight decay of 0.0001. The first two
stages use batches of up to 64 samples and run for at most 80 epochs
with early stopping. We then refit the quality head on the full training
set for the number of epochs determined by internal validation.
We train DGPR for 20 epochs with a batch size of 32 and set
$\lambda_{\mathrm{ch}}$ and $\lambda_{\mathrm{res}}$ to 0.2 and 0.01,
respectively. On Synapse, Kvasir-SEG, and OIMHS, the refined DGPR
logits determine the final ranking. On BUSI, an auxiliary linear ranker
combines the DGPR logits, predicted quality scores, regional features,
and disagreement interactions to refine the ranking.

\subsection{Comparison with Existing Methods}
\label{sec:existing_systems}

Table~\ref{tab:overall_segmentation} and Fig.~\ref{fig:radar_comparison}
compare methods under two conditions. In Group A, all methods receive
the same box prompts but generate their own masks. The baselines are
SAM-U~\cite{deng2023samu}, SAM-HQ~\cite{ke2023samhq},
SAM 2.1~\cite{ravi2025sam2}, SAM-Med2D~\cite{cheng2023sammed2dcode},
and SAM~\cite{kirillov2023sam} with native score selection.
Group B holds the MedSAM predictions fixed and compares native score
selection, Uncertainty-Guided Multi-Prompt (UGMP) fusion from
MedSAM-U~\cite{zhou2026medsamu}, and MedJev-U. UGMP averages the
three low-resolution probability maps before resizing and binarization.

MedJev-U achieves the highest Dice and lowest HD95 on all four datasets.
Its Dice exceeds that of the strongest Group A baseline on each dataset
by 1.85--5.62 percentage points. The largest gains are on BUSI (4.66 points over SAM 2.1) and
Kvasir-SEG (5.62 points over SAM-HQ).

With the MedSAM predictions held fixed, MedJev-U improves Dice by
1.56--8.16 percentage points over native score selection and by
0.76--8.05 points over UGMP. HD95 also decreases relative to both
baselines on every dataset. The difference between selection and
averaging is most pronounced on Synapse, where MedJev-U achieves
a Dice of 87.78\% and an HD95 of 16.94 pixels, compared with
79.73\% and 42.08 pixels for UGMP.

\subsection{Ablation Studies}
\label{sec:ablation}

\begin{table}[!ht]
\centering
\caption{Ablation of candidate-wise disagreement descriptors (CDD). Dice (\%, $\uparrow$). Best results are in \textbf{bold}.}
\label{tab:ablation_cdd}
\footnotesize
\setlength{\tabcolsep}{2pt}
\renewcommand{\arraystretch}{1.10}
\begin{tabular*}{\columnwidth}{@{\extracolsep{\fill}}cccccc@{}}
\toprule
$u^{(1)}$ & $u^{(2)}$ & \textbf{Synapse} & \textbf{BUSI} & \textbf{Kvasir-SEG} & \textbf{OIMHS} \\
\midrule
--- & --- & 83.81 & 86.75 & 90.90 & 80.88 \\
$\checkmark$ & --- & 87.63 & 88.60 & 91.22 & 82.27 \\
--- & $\checkmark$ & 87.71 & 88.57 & 91.31 & 82.24 \\
$\checkmark$ & $\checkmark$ & \textbf{87.78} & \textbf{90.80} & \textbf{92.41} & \textbf{83.51} \\
\bottomrule
\end{tabular*}
\end{table}

\noindent\textit{Contribution of CDD.}
Table~\ref{tab:ablation_cdd} compares the two candidate-wise disagreement
descriptors individually and in combination. On BUSI, the auxiliary
linear ranker is refitted for each reduced configuration using the
corresponding DGPR logits and quality scores, with hyperparameters fixed
to those of the full model. The full configuration retains its original ranker.

Each descriptor alone improves Dice on all four datasets. Their
combination yields the highest Dice on each dataset. Relative to the configuration without CDD, the joint use of both
descriptors improves Dice by 1.51--4.05 percentage points. The additional
gains over the best single-descriptor variants reach 2.20 and 1.24
percentage points on BUSI and OIMHS, respectively.

\begin{table}[!ht]
\centering
\caption{Cumulative ablation of DGPR. The first row uses only the Pointer. Subsequent rows add the pairwise scorer, directed visual evidence ($R_{ij}$), and diversity gate ($D_{ij}$). Dice (\%, $\uparrow$). Best results are in \textbf{bold}.}
\label{tab:ablation_dgpr}
\footnotesize
\setlength{\tabcolsep}{2pt}
\renewcommand{\arraystretch}{1.10}
\begin{tabular*}{\columnwidth}{@{\extracolsep{\fill}}ccccccc@{}}
\toprule
\textbf{Pair.} & $R_{ij}$ & $D_{ij}$ & \textbf{Synapse} & \textbf{BUSI} & \textbf{Kvasir-SEG} & \textbf{OIMHS} \\
\midrule
--- & --- & --- & 85.64 & 88.59 & 91.11 & 81.63 \\
$\checkmark$ & --- & --- & 86.23 & 89.91 & 92.03 & 82.50 \\
$\checkmark$ & $\checkmark$ & --- & 86.52 & 90.27 & 92.29 & 82.67 \\
$\checkmark$ & $\checkmark$ & $\checkmark$ & \textbf{87.78} & \textbf{90.80} & \textbf{92.41} & \textbf{83.51} \\
\bottomrule
\end{tabular*}
\end{table}

\noindent\textit{Effectiveness of DGPR.}
Table~\ref{tab:ablation_dgpr} shows how Dice changes as we add the
pairwise scorer, directed visual evidence, and diversity gate in
sequence. On BUSI, Pointer-only selection omits the auxiliary ranker.
For the intermediate configurations, we refit the ranker with fixed
hyperparameters, adding regional features with $R_{ij}$ and
disagreement interactions with $D_{ij}$. The full configuration retains
its original ranker. Dice increases at each step on all four datasets.
Diversity gating adds 1.26 percentage points on Synapse and 0.84 on
OIMHS. The full configuration improves Dice by 1.30--2.21 percentage
points over Pointer-only selection.

\begin{table}[!ht]
\centering
\caption{Ablation of CDD in quality assessment of selected masks. MAE measures quality-score error against reference Dice. AUROC evaluates qualification at Dice $\geq 0.85$. Best results per dataset and metric in \textbf{bold}.}
\label{tab:ablation_quality}
\footnotesize
\setlength{\tabcolsep}{3pt}
\renewcommand{\arraystretch}{1.10}
\begin{tabular*}{\columnwidth}{@{\extracolsep{\fill}}lcccc@{}}
\toprule
 & \multicolumn{2}{c}{\textbf{w/o CDD}} & \multicolumn{2}{c}{\textbf{Full Quality}} \\
\cmidrule(lr){2-3}\cmidrule(lr){4-5}
\textbf{Dataset} & MAE $\downarrow$ & AUROC $\uparrow$ & MAE $\downarrow$ & AUROC $\uparrow$ \\
\midrule
Synapse    & 0.0644 & 0.9096 &  \textbf{0.0625} & \textbf{0.9210} \\
BUSI       & 0.0537 & 0.7957 & \textbf{0.0459} & \textbf{0.8719} \\
Kvasir-SEG & \textbf{0.0423} & 0.9232 & 0.0426 & \textbf{0.9494} \\
OIMHS      & 0.0681 & 0.9327 & \textbf{0.0629} & \textbf{0.9553} \\
\bottomrule
\end{tabular*}
\end{table}

\noindent\textit{CDD for quality assessment.}
With the selected masks held fixed, adding CDD improves qualification
AUROC by 0.0114--0.0762 across the four datasets
(Table~\ref{tab:ablation_quality}). The effect on Score varies.
MAE decreases on Synapse, BUSI, and OIMHS but increases slightly
on Kvasir-SEG, from 0.0423 to 0.0426. BUSI shows the largest change
in both metrics. MAE falls from 0.0537 to 0.0459, and AUROC rises
from 0.7957 to 0.8719.

\subsection{Judgment Consistency and Decision Analysis}
\label{sec:judgment_consistency}

\begin{figure*}[!t]
\centering
\includegraphics[width=\textwidth]{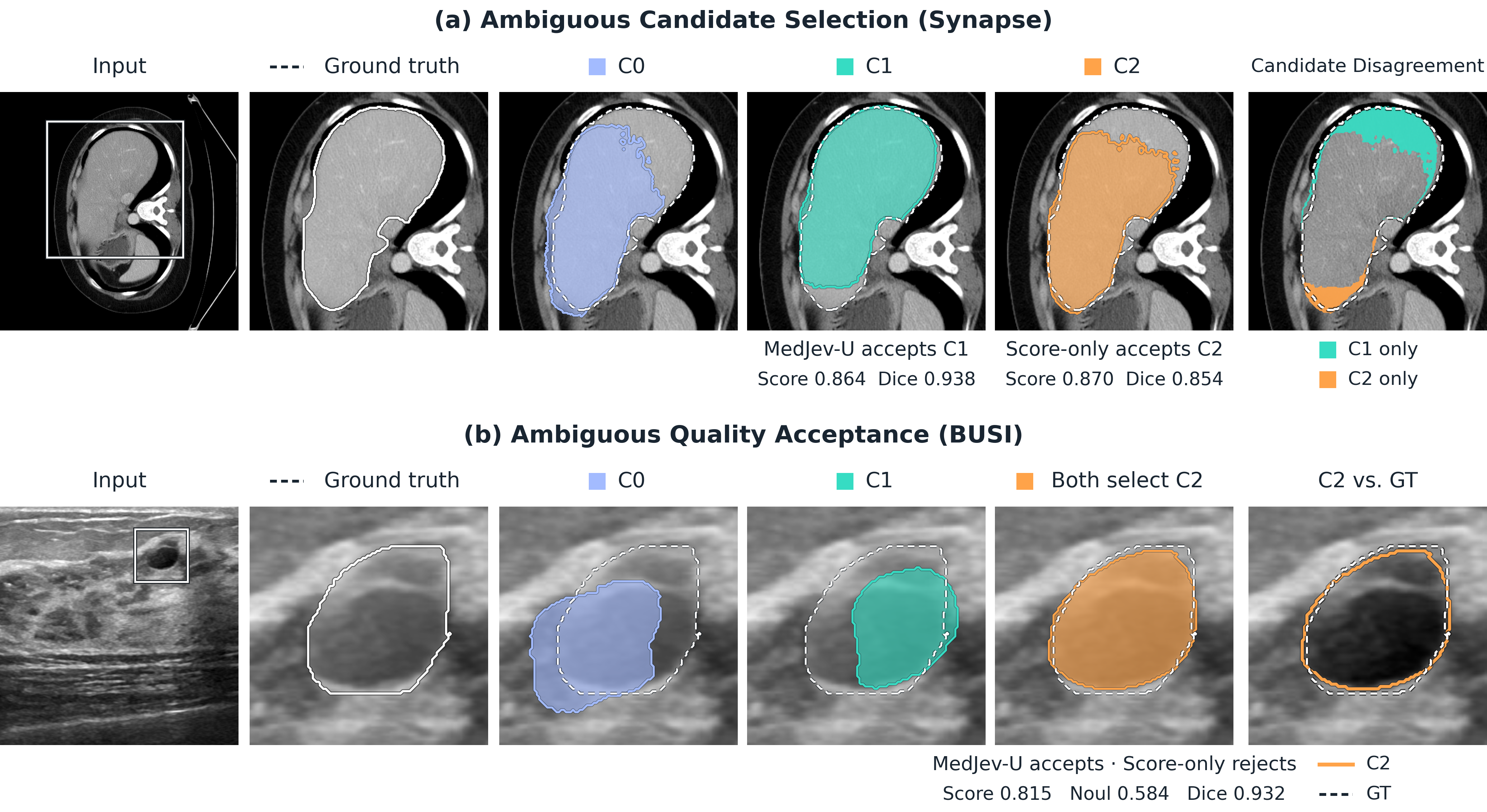}
\caption{Representative ambiguous decision cases on (a) Synapse (case0035:82) and (b) BUSI (benign\_182). Colored regions denote candidate masks, with reference contours shown in white. The last column highlights regions exclusive to C1 or C2 in (a) and compares C2 with the ground-truth contour in (b). Dice denotes reference Dice, and Noul denotes the predicted qualification probability $p^{\mathrm{yes}}$.}
\label{fig:ambiguous_decision_cases}
\end{figure*}

We first examine how often Choice favors the candidate with the
highest Score and how the two selections compare when they differ.
We use the final Choice ranking for each test image or slice. On BUSI, this ranking includes the auxiliary ranker, which
also uses predicted quality scores.

Choice--Score agreement (CSA) is the fraction of all test samples for
which the selected mask has the highest Score, including ties.
Choice--Noul agreement (CNA) measures how often Choice selects a mask
with $p_{i^*}^{\mathrm{yes}}\geq0.5$ among samples with at least one
candidate meeting this probability threshold. When Choice and Score
favor different masks, we compare the reference Dice of their selections.

We also compare the two policies at matched coverage. The Score-only
policy selects the candidate with the highest Score and uses that Score
for acceptance. The typed policy selects with Choice and accepts when
$S_{i^*}+p_{i^*}^{\mathrm{yes}}\geq1.35$. We adjust the Score-only
cutoff so that both policies accept the same number of samples on each
dataset. False-acceptance risk is the fraction of accepted masks with
reference Dice below $0.85$.


\begin{table}[!t]
\centering
\caption{Cross-type judgment agreement and decision performance (\%). Dice is measured before rejection. Cov. denotes coverage. Risk is the proportion of accepted masks with reference Dice $<0.85$. Arrows indicate Score-only $\to$ Typed. Risk is compared at matched coverage over test images or slices.}
\label{tab:four_dataset_judgment}
\footnotesize
\setlength{\tabcolsep}{1.5pt}
\renewcommand{\arraystretch}{1.10}
\begin{tabular*}{\columnwidth}{@{\extracolsep{\fill}}lccccc@{}}
\toprule
\textbf{Dataset} & \textbf{CSA} & \textbf{CNA} & \textbf{Dice} $\uparrow$ & \textbf{Cov.} & \textbf{Risk} $\downarrow$ \\
\midrule
Synapse & 88.27 & 99.60 & 87.27$\to$\textbf{87.78} & 78.92 & 5.82$\to$\textbf{4.82} \\
BUSI & 57.60 & 97.35 & 90.74$\to$\textbf{90.80} & 88.00 & 10.00$\to$\textbf{8.18} \\
Kvasir-SEG & 68.50 & 98.88 & 91.98$\to$\textbf{92.41} & 87.00 & 4.02$\to$\textbf{3.45} \\
OIMHS & 31.98 & 95.76 & 82.81$\to$\textbf{83.51} & 63.56 & 10.19$\to$\textbf{7.64} \\
\bottomrule
\end{tabular*}
\end{table}

CNA ranges from 95.76\% to 99.60\% (Table~\ref{tab:four_dataset_judgment}).
Thus, when at least one candidate has a qualification probability of
0.5 or higher, Choice usually selects a mask meeting that probability
threshold.
Agreement on the top-ranked mask varies more widely. CSA ranges
from 31.98\% on OIMHS to 88.27\% on Synapse. Of the 358 cases in
which Choice and Score disagree, Choice selects the mask with higher
reference Dice in 236 cases and Score in 118. The remaining four
pairs have equal Dice. This difference illustrates the complementary
role of relative comparison in mask selection.

Before rejection, the typed policy improves selected-mask Dice by
0.06--0.70 percentage points over the Score-only policy. At matched
coverage, it reduces false-acceptance risk by 0.57--2.55 percentage
points. The largest reduction occurs on OIMHS, where risk falls from
10.19\% to 7.64\% at 63.56\% coverage. On BUSI, the two policies differ by just 0.06 points in Dice, yet
risk falls from 10.00\% to 8.18\% at 88.00\% coverage. This result
illustrates the role of qualification in decisions beyond mask selection.

The Synapse example in Fig.~\ref{fig:ambiguous_decision_cases}(a)
illustrates a difference in selection. C1 and C2 receive similar
Scores (0.8643 and 0.8699), despite substantial differences in the predicted regions. Both policies accept their selections. Choice
selects C1, with a reference Dice of 0.9382, and the Score-only
policy selects C2, with a reference Dice of 0.8542.

In the BUSI example (Fig.~\ref{fig:ambiguous_decision_cases}(b)),
the policies select the same mask, C2, but differ on acceptance.
Although its reference Dice is 0.9317, its Score of 0.8151 falls
below the matched-coverage cutoff of 0.8426. The Score-only policy
therefore rejects it. Adding the qualification probability of 0.5843
gives a joint score of 1.3994, above the acceptance threshold of
1.35, so MedJev-U returns C2.

\begin{figure*}[!t]
\centering
\includegraphics[width=0.80\textwidth]{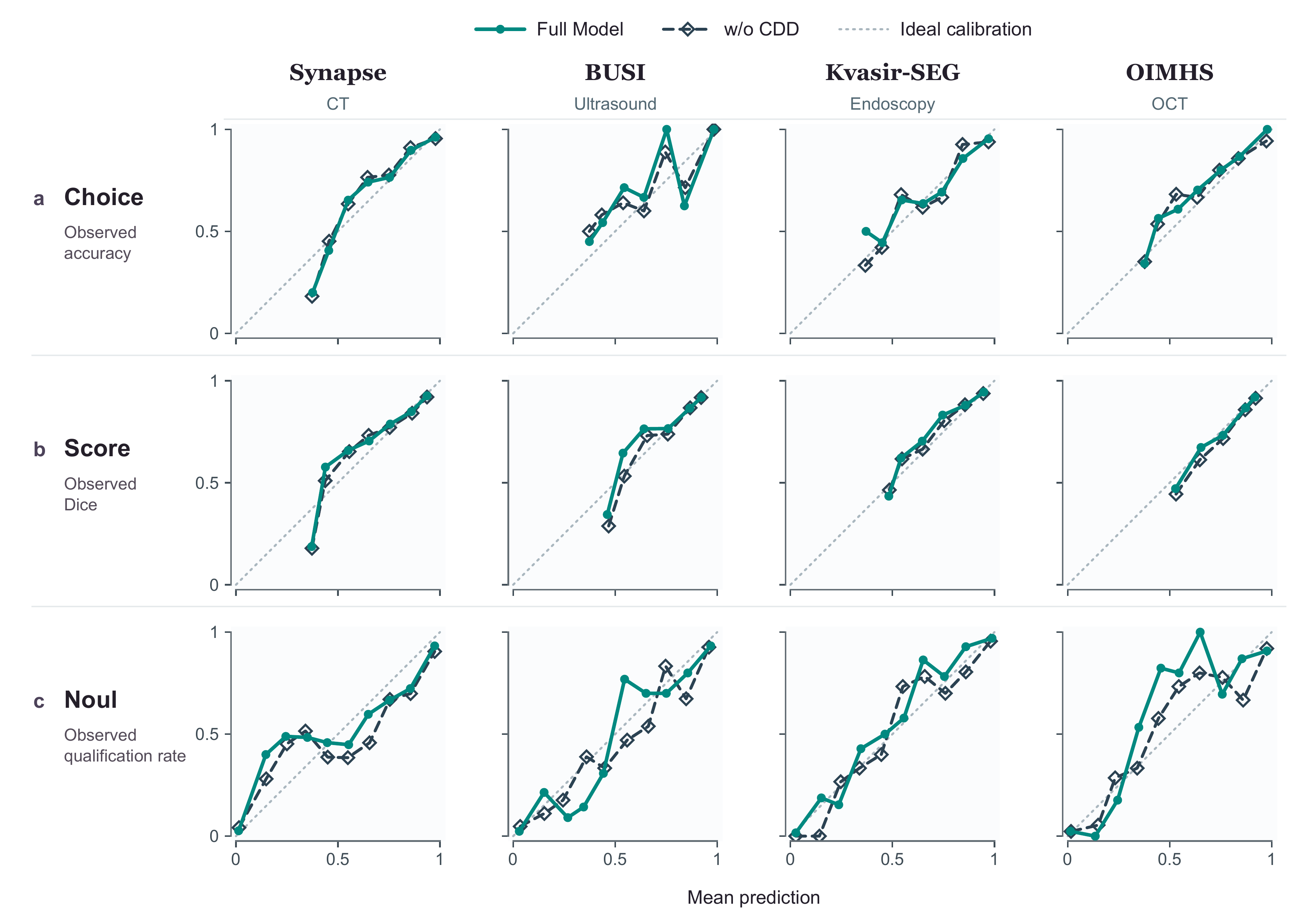}
\caption{Reliability diagrams for (a) Choice, (b) Score, and (c) Noul on four datasets. The horizontal axis is the mean prediction in each nonempty bin. The vertical axis is the observed selection accuracy, mean reference Dice, or qualification rate, respectively. Solid lines with circles represent the full model, and dashed lines with diamonds represent the model without CDD. The dotted diagonal indicates ideal calibration.}
\label{fig:four_dataset_calibration}
\end{figure*}

\begin{figure*}[!t]
\centering
\includegraphics[width=\textwidth]{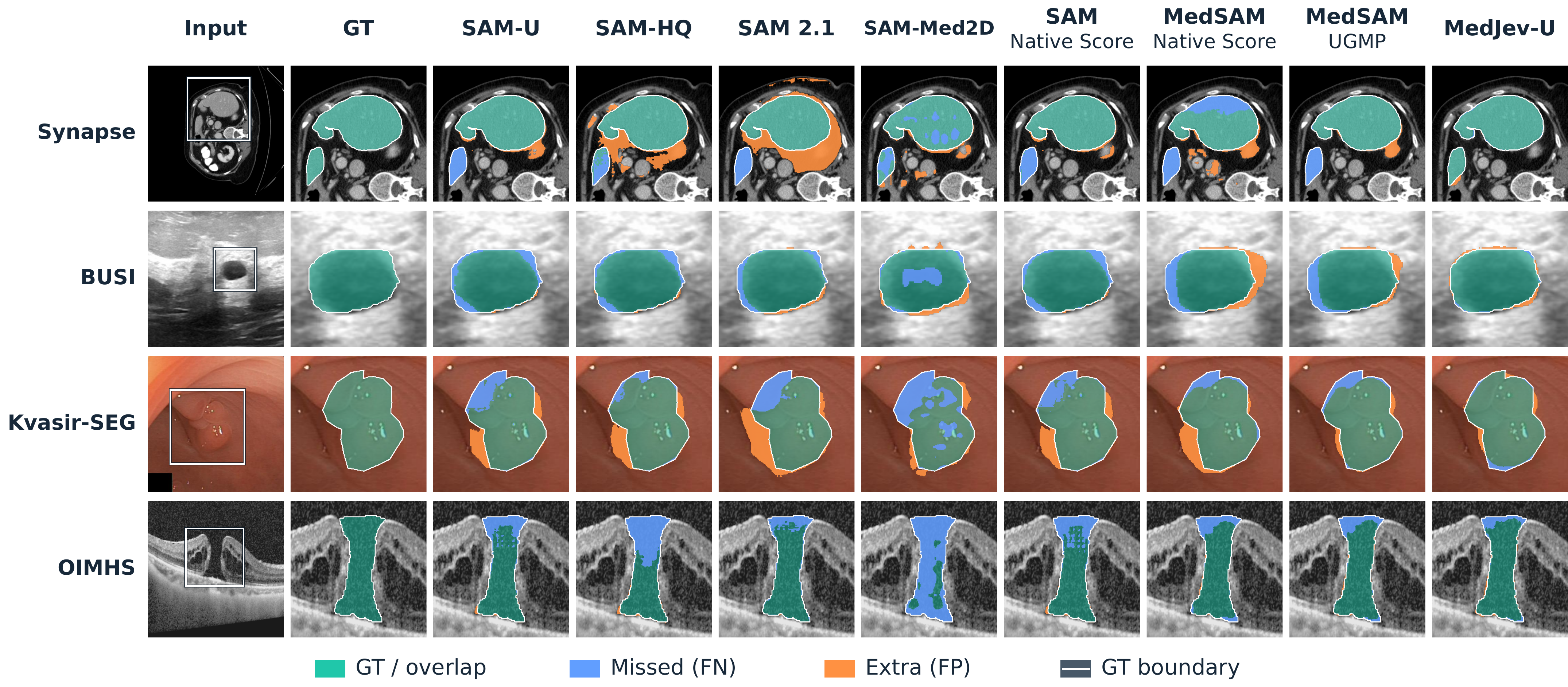}
\caption{Qualitative comparison of segmentation results across four imaging modalities. White boxes indicate regions enlarged for visualization. Green denotes the reference region in the GT column and correctly segmented regions in the prediction columns. Blue and orange indicate false-negative and false-positive regions, respectively. White contours indicate ground-truth boundaries.}
\label{fig:qualitative_comparison}
\end{figure*}

\subsection{Calibration Analysis}
\label{sec:calibration}

We compare calibration with and without CDD on the same candidate
pools, retaining directed visual evidence and diversity gating in
both models. For Choice, we compare the highest DGPR probability
with the frequency at which the corresponding candidate attains
the highest reference Dice. Ties count as correct. On BUSI, we
evaluate these probabilities before auxiliary ranking.

For Score and Noul, we evaluate every candidate in the pool. We
compare Score with reference Dice and Noul with the observed
frequency of Dice $\geq0.85$. For each judgment, we divide predictions
into ten equal-width bins and compute the absolute difference between
the mean prediction and the mean observed value in each nonempty bin.
We average these differences in proportion to bin size to obtain
expected calibration error (ECE) for Choice and Noul and score
calibration error (SCE) for Score. We also report MAE over individual
candidates.

\begin{table}[!t]
\centering
\caption{Calibration and quality estimation with and without CDD. Choice ECE evaluates DGPR outputs before auxiliary ranking on BUSI. Score SCE, Score MAE, and Noul ECE are evaluated over all candidates. Mean denotes the equally weighted average across datasets. Lower values are better. The lower value in each pair is in \textbf{bold}.}
\label{tab:four_dataset_calibration}
\footnotesize
\setlength{\tabcolsep}{2pt}
\renewcommand{\arraystretch}{1.08}
\begin{tabular*}{\columnwidth}{@{\extracolsep{\fill}}llcccc@{}}
\toprule
& & \textbf{Choice} & \multicolumn{2}{c}{\textbf{Score}} & \textbf{Noul} \\
\cmidrule(lr){3-3}\cmidrule(lr){4-5}\cmidrule(lr){6-6}
\textbf{Dataset} & \textbf{CDD} & ECE $\downarrow$ & SCE $\downarrow$ & MAE $\downarrow$ & ECE $\downarrow$ \\
\midrule
Synapse & w/o & 0.0514 & 0.0491 & 0.0942 & 0.0804 \\
 & Full & \textbf{0.0468} & \textbf{0.0483} & \textbf{0.0909} & \textbf{0.0571} \\
\addlinespace[2pt]
BUSI & w/o & \textbf{0.1023} & \textbf{0.0107} & 0.0686 & 0.0719 \\
 & Full & 0.1048 & 0.0160 & \textbf{0.0569} & \textbf{0.0580} \\
\addlinespace[2pt]
Kvasir-SEG & w/o & 0.0574 & \textbf{0.0156} & 0.0517 & 0.0386 \\
 & Full & \textbf{0.0334} & 0.0173 & \textbf{0.0456} & \textbf{0.0301} \\
\addlinespace[2pt]
OIMHS & w/o & 0.0681 & 0.0264 & 0.0679 & \textbf{0.0573} \\
 & Full & \textbf{0.0634} & \textbf{0.0166} & \textbf{0.0663} & 0.0707 \\
\midrule
Mean & w/o & 0.0698 & 0.0255 & 0.0706 & 0.0621 \\
 & Full & \textbf{0.0621} & \textbf{0.0246} & \textbf{0.0649} & \textbf{0.0540} \\
\bottomrule
\end{tabular*}
\end{table}

Adding CDD reduces mean ECE by approximately 11\% for Choice and
13\% for Noul (Table~\ref{tab:four_dataset_calibration} and
Fig.~\ref{fig:four_dataset_calibration}). For each judgment, ECE
decreases on three datasets. It increases for Choice on BUSI and
for Noul on OIMHS. Candidate-level MAE decreases on all four datasets,
with the cross-dataset mean decreasing by approximately 8\%. On BUSI and Kvasir-SEG, however,
SCE increases despite the lower MAE. These two datasets illustrate that lower candidate-level MAE does not
necessarily imply lower calibration error.

\subsection{Qualitative Analysis}
\label{sec:qualitative}

Fig.~\ref{fig:qualitative_comparison} illustrates representative segmentation
errors across four imaging modalities. These include missed regions of
the liver in Synapse, local boundary deviations in BUSI and Kvasir-SEG,
and incomplete delineation of the macular hole in OIMHS. MedJev-U
better preserves these structures in the illustrated examples.

Comparisons with shared MedSAM candidates reveal differences in both
segmentation accuracy and local structure preservation. In particular,
MedJev-U retains regions missed by native score selection and avoids
some of the boundary errors observed with probability averaging. The
examples illustrate how candidate judgment can reduce segmentation
errors arising from prompt variability while preserving the original
MedSAM predictions.

\section{Conclusion}
\label{sec:conclusion}

MedJev-U adapts the Jev paradigm to mask selection and quality assessment under prompt variability. Pairwise refinement improves selected-mask Dice across four imaging modalities. When Choice and Score favor different candidates, Choice identifies the more accurate mask twice as often as Score. Candidate-wise disagreement descriptors improve qualification AUROC on all four datasets and reduce cross-dataset mean calibration errors for DGPR-based Choice and Noul. At matched coverage, Choice-based selection followed by joint Score and Noul acceptance reduces false-acceptance risk on every dataset. MedJev-U thus improves both the choice of a mask and the decision to accept it within a fixed MedSAM candidate pool.

\bibliographystyle{IEEEtran}
\bibliography{refs/ieee_control,refs/references}

@IEEEtranBSTCTL{TMI:BSTcontrol,
  CTLuse_forced_etal = "yes",
  CTLmax_names_forced_etal = "6",
  CTLnames_show_etal = "1"
}

@inproceedings{kirillov2023sam,
  title = {{Segment Anything}},
  author = {Kirillov, Alexander and Mintun, Eric and Ravi, Nikhila and Mao, Hanzi and Rolland, Chloe and Gustafson, Laura and Xiao, Tete and Whitehead, Spencer and Berg, Alexander C. and Lo, Wan-Yen and Dollar, Piotr and Girshick, Ross},
  booktitle = {{Proceedings of the IEEE/CVF International Conference on Computer Vision (ICCV)}},
  year = {2023},
  pages = {4015--4026},
  doi = {10.1109/ICCV51070.2023.00371},
  url = {https://openaccess.thecvf.com/content/ICCV2023/html/Kirillov_Segment_Anything_ICCV_2023_paper.html}
}

@article{ma2024medsam,
  title = {{Segment Anything in Medical Images}},
  author = {Ma, Jun and He, Yuting and Li, Feifei and Han, Lin and You, Chenyu and Wang, Bo},
  journal = {{Nature Communications}},
  year = {2024},
  volume = {15},
  pages = {654},
  doi = {10.1038/s41467-024-44824-z},
  url = {https://www.nature.com/articles/s41467-024-44824-z}
}

@article{wu2025medsa,
  title = {{Medical SAM Adapter: Adapting Segment Anything Model for Medical Image Segmentation}},
  author = {Wu, Junde and Wang, Ziyue and Hong, Mingxuan and Ji, Wei and Fu, Huazhu and Xu, Yanwu and Xu, Min and Jin, Yueming},
  journal = {{Medical Image Analysis}},
  year = {2025},
  volume = {102},
  pages = {103547},
  doi = {10.1016/j.media.2025.103547},
  url = {https://www.sciencedirect.com/science/article/pii/S1361841525000945}
}

@article{chen2024masam,
  title = {{MA-SAM: Modality-Agnostic SAM Adaptation for 3D Medical Image Segmentation}},
  author = {Chen, Cheng and Miao, Juzheng and Wu, Dufan and Zhong, Aoxiao and Yan, Zhiling and Kim, Sekeun and Hu, Jiang and Liu, Zhengliang and Sun, Lichao and Li, Xiang and Liu, Tianming and Heng, Pheng-Ann and Li, Quanzheng},
  journal = {{Medical Image Analysis}},
  year = {2024},
  volume = {98},
  pages = {103310},
  doi = {10.1016/j.media.2024.103310},
  url = {https://www.sciencedirect.com/science/article/pii/S1361841524002354}
}

@inproceedings{deng2023samu,
  title = {{SAM-U: Multi-box Prompts Triggered Uncertainty Estimation for Reliable SAM in Medical Image}},
  author = {Deng, Guoyao and Zou, Ke and Ren, Kai and Wang, Meng and Yuan, Xuedong and Ying, Sancong and Fu, Huazhu},
  booktitle = {{Medical Image Computing and Computer Assisted Intervention -- MICCAI 2023 Workshops}},
  year = {2023},
  publisher = {Springer},
  pages = {368--377},
  doi = {10.1007/978-3-031-47425-5_33},
  url = {https://dblp.org/rec/conf/miccai/DengZRWYYF23.html}
}

@inproceedings{yao2024fnpc,
  title = {{FNPC-SAM: Uncertainty-Guided False Negative/Positive Control for SAM on Noisy Medical Images}},
  author = {Yao, Xing and Liu, Han and Hu, Dewei and Lu, Daiwei and Lou, Ange and Li, Hao and Deng, Ruining and Arenas, Gabriel and Oguz, Baris and Schwartz, Nadav and Byram, Brett C. and Oguz, Ipek},
  booktitle = {{Medical Imaging 2024: Image Processing}},
  year = {2024},
  volume = {12926},
  publisher = {SPIE},
  pages = {1292602},
  doi = {10.1117/12.3006867},
  url = {https://doi.org/10.1117/12.3006867}
}

@article{zhou2026medsamu,
  title = {{MedSAM-U: Uncertainty-Guided Auto Multi-Prompt Adaptation for Reliable MedSAM}},
  author = {Zhou, Nan and Zou, Ke and Ren, Kai and Luo, Mengting and He, Linchao and Wang, Meng and Chen, Yidi and Zhang, Yi and Chen, Hu and Fu, Huazhu},
  journal = {{IEEE Transactions on Circuits and Systems for Video Technology}},
  year = {2026},
  volume = {36},
  number = {3},
  pages = {3768--3781},
  doi = {10.1109/TCSVT.2025.3620396},
  url = {https://ieeexplore.ieee.org/document/11201277}
}

@inproceedings{burges2005ranknet,
  title = {{Learning to Rank Using Gradient Descent}},
  author = {Burges, Christopher J. C. and Shaked, Tal and Renshaw, Erin and Lazier, Ari and Deeds, Matt and Hamilton, Nicole and Hullender, Gregory N.},
  booktitle = {{Proceedings of the 22nd International Conference on Machine Learning (ICML)}},
  year = {2005},
  pages = {89--96},
  doi = {10.1145/1102351.1102363},
  url = {https://mlanthology.org/icml/2005/burges2005icml-learning/}
}

@inproceedings{yang2026dss,
  title = {{Discover, Segment, and Select: A Progressive Mechanism for Zero-Shot Camouflaged Object Segmentation}},
  author = {Yang, Yilong and Tian, Jianxin and Zhang, Shengchuan and Cao, Liujuan},
  booktitle = {{Proceedings of the IEEE/CVF Conference on Computer Vision and Pattern Recognition (CVPR)}},
  year = {2026},
  pages = {34745--34754},
  url = {https://openaccess.thecvf.com/content/CVPR2026/html/Yang_Discover_Segment_and_Select_A_Progressive_Mechanism_for_Zero-shot_Camouflaged_CVPR_2026_paper.html}
}

@article{matsui2026jev,
  title = {{Title and Abstract Screening for Systematic Reviews with Jev, a Decision Model: Comparison with Generative Large Language Models}},
  author = {Matsui, Kentaro and Takaesu, Yoshikazu},
  journal = {{Information}},
  year = {2026},
  volume = {17},
  number = {11},
  pages = {1160},
  doi = {10.3390/info17111160},
  url = {https://www.mdpi.com/2078-2489/17/11/1160}
}

@inproceedings{robinson2018quality,
  title = {{Real-Time Prediction of Segmentation Quality}},
  author = {Robinson, Robert and Oktay, Ozan and Bai, Wenjia and Valindria, Vanya V. and Sanghvi, Mihir M. and Aung, Nay and Paiva, Jose M. and Zemrak, Filip and Fung, Kenneth and Lukaschuk, Elena and Lee, Aaron M. and Carapella, Valentina and Kim, Young Jin and Kainz, Bernhard and Piechnik, Stefan K. and Neubauer, Stefan and Petersen, Steffen E. and Page, Chris and Rueckert, Daniel and Glocker, Ben},
  booktitle = {{Medical Image Computing and Computer Assisted Intervention -- MICCAI 2018}},
  year = {2018},
  publisher = {Springer},
  pages = {578--585},
  doi = {10.1007/978-3-030-00937-3_66},
  url = {https://research.monash.edu/en/publications/real-time-prediction-of-segmentation-quality/}
}

@article{specktor2025segqc,
  title = {{SegQC: A Segmentation Network-Based Framework for Multi-Metric Segmentation Quality Control and Segmentation Error Detection in Volumetric Medical Images}},
  author = {Specktor-Fadida, Bella and Ben-Sira, Liat and Ben-Bashat, Dafna and Joskowicz, Leo},
  journal = {{Medical Image Analysis}},
  year = {2025},
  volume = {103},
  pages = {103638},
  doi = {10.1016/j.media.2025.103638},
  url = {https://www.sciencedirect.com/science/article/pii/S1361841525001859}
}

@inproceedings{senbi2026evanyseg,
  title = {{Coherence-Based Segmentation Quality Evaluator Trained on a Large Collection of Annotated Medical Images}},
  author = {Senbi, Ahjol and Huang, Tianyu and Lyu, Fei and Li, Qing and Tao, Yuhui and Shao, Wei and Chen, Qiang and Wang, Chengyan and Wang, Shuo and Zhou, Tao and Zhang, Yizhe},
  booktitle = {{Pattern Recognition and Computer Vision -- PRCV 2025 Proceedings}},
  year = {2026},
  series = {Lecture Notes in Computer Science},
  volume = {16284},
  publisher = {Springer},
  pages = {238--253},
  doi = {10.1007/978-981-95-5634-2_17},
  url = {https://scholars.hkbu.edu.hk/en/publications/coherence-based-segmentation-quality-evaluator-trained-onalarge-c/}
}

@article{zenk2025benchmark,
  title = {{Comparative Benchmarking of Failure Detection Methods in Medical Image Segmentation: Unveiling the Role of Confidence Aggregation}},
  author = {Zenk, Maximilian and Zimmerer, David and Isensee, Fabian and Traub, Jeremias and Norajitra, Tobias and Jaeger, Paul F. and Maier-Hein, Klaus},
  journal = {{Medical Image Analysis}},
  year = {2025},
  volume = {101},
  pages = {103392},
  doi = {10.1016/j.media.2024.103392},
  url = {https://www.sciencedirect.com/science/article/pii/S1361841524003177}
}

@inproceedings{geifman2019selectivenet,
  title = {{SelectiveNet: A Deep Neural Network with an Integrated Reject Option}},
  author = {Geifman, Yonatan and El-Yaniv, Ran},
  booktitle = {{Proceedings of the 36th International Conference on Machine Learning (ICML)}},
  year = {2019},
  series = {Proceedings of Machine Learning Research},
  volume = {97},
  publisher = {PMLR},
  pages = {2151--2159},
  url = {https://proceedings.mlr.press/v97/geifman19a.html}
}

@misc{synapse2015btcv,
  author       = {Landman, Bennett and Xu, Zhoubing and Iglesias, Juan Eugenio and Styner, Martin and Langerak, Thomas Robin and Klein, Arno},
  title        = {2015 {MICCAI} Multi-Atlas Labeling Beyond the Cranial Vault -- Workshop and Challenge},
  year         = {2015},
  howpublished = {Synapse, syn3193805 (edited challenge dataset)},
  doi          = {10.7303/syn3193805},
  url          = {https://www.synapse.org/Synapse:syn3193805/wiki/89480}
}

@article{aldhabyani2020busi,
  author  = {Al-Dhabyani, Walid and Gomaa, Mohammed and Khaled, Hussien and Fahmy, Aly},
  title   = {Dataset of breast ultrasound images},
  journal = {Data in Brief},
  volume  = {28},
  pages   = {104863},
  year    = {2020},
  doi     = {10.1016/j.dib.2019.104863}
}

@inproceedings{jha2020kvasirseg,
  author    = {Jha, Debesh and Smedsrud, Pia H. and Riegler, Michael A. and Halvorsen, P{\aa}l and de Lange, Thomas and Johansen, Dag and Johansen, H{\aa}vard D.},
  title     = {{Kvasir-SEG}: A Segmented Polyp Dataset},
  booktitle = {MultiMedia Modeling},
  series    = {Lecture Notes in Computer Science},
  volume    = {11962},
  pages     = {451--462},
  publisher = {Springer},
  year      = {2020},
  doi       = {10.1007/978-3-030-37734-2_37}
}

@inproceedings{ke2023samhq,
  author = {Ke, Lei and Ye, Mingqiao and Danelljan, Martin and Liu, Yifan and Tai, Yu-Wing and Tang, Chi-Keung and Yu, Fisher},
  title = {Segment Anything in High Quality},
  booktitle = {Advances in Neural Information Processing Systems},
  volume = {36},
  year = {2023},
  doi = {10.52202/075280-1303},
  url = {https://proceedings.neurips.cc/paper_files/paper/2023/hash/5f828e38160f31935cfe9f67503ad17c-Abstract-Conference.html}
}

@inproceedings{ravi2025sam2,
  author = {Ravi, Nikhila and Gabeur, Valentin and Hu, Yuan-Ting and Hu, Ronghang and Ryali, Chaitanya and Ma, Tengyu and Khedr, Haitham and R{\"a}dle, Roman and Rolland, Chloe and Gustafson, Laura and Mintun, Eric and Pan, Junting and Alwala, Kalyan Vasudev and Carion, Nicolas and Wu, Chao-Yuan and Girshick, Ross and Doll{\'a}r, Piotr and Feichtenhofer, Christoph},
  title = {{SAM 2}: Segment Anything in Images and Videos},
  booktitle = {International Conference on Learning Representations},
  year = {2025},
  url = {https://proceedings.iclr.cc/paper_files/paper/2025/hash/45c1f6a8cbf2da59ebf2c802b4f742cd-Abstract-Conference.html}
}

@misc{cheng2023sammed2dcode,
  author = {Cheng, Junlong and Ye, Jin and Deng, Zhongying and Chen, Jianpin and Li, Tianbin and Wang, Haoyu and Su, Yanzhou and Huang, Ziyan and Chen, Jilong and Jiang, Lei and Sun, Hui and He, Junjun and Zhang, Shaoting and Zhu, Min and Qiao, Yu},
  title = {{SAM-Med2D}: Official Implementation},
  year = {2023},
  howpublished = {GitHub software repository},
  url = {https://github.com/OpenGVLab/SAM-Med2D}
}

@article{mehrtash2020calibration,
  author = {Mehrtash, Alireza and Wells, III, William M. and Tempany, Clare M. and Abolmaesumi, Purang and Kapur, Tina},
  title = {Confidence Calibration and Predictive Uncertainty Estimation for Deep Medical Image Segmentation},
  journal = {IEEE Transactions on Medical Imaging},
  year = {2020},
  volume = {39},
  number = {12},
  pages = {3868--3878},
  doi = {10.1109/TMI.2020.3006437}
}

@inproceedings{wang2026dicop,
  author = {Wang, Xinyu and Liu, Jiayao and Wang, Youlin and Su, Jiawei and Luo, Zhiming and Lian, Sheng},
  title = {{DiCoP-SAM}: Disagreement-Band Guided Corrective Prompting for Collaborative Semi-Supervised Medical Image Segmentation},
  booktitle = {Medical Image Computing and Computer Assisted Intervention -- MICCAI 2026},
  year = {2026},
  series = {Lecture Notes in Computer Science},
  volume = {16880},
  publisher = {Springer Nature Switzerland},
  pages = {119--129},
  doi = {10.1007/978-3-032-38069-2_12}
}

@article{carreira2012cpmc,
  author = {Carreira, Jo{\~a}o and Sminchisescu, Cristian},
  title = {{CPMC}: Automatic Object Segmentation Using Constrained Parametric Min-Cuts},
  journal = {IEEE Transactions on Pattern Analysis and Machine Intelligence},
  year = {2012},
  volume = {34},
  number = {7},
  pages = {1312--1328},
  doi = {10.1109/TPAMI.2011.231}
}

@article{valindria2017rca,
  author = {Valindria, Vanya V. and Lavdas, Ioannis and Bai, Wenjia and Kamnitsas, Konstantinos and Aboagye, Eric O. and Rockall, Andrea G. and Rueckert, Daniel and Glocker, Ben},
  title = {Reverse Classification Accuracy: Predicting Segmentation Performance in the Absence of Ground Truth},
  journal = {IEEE Transactions on Medical Imaging},
  year = {2017},
  volume = {36},
  number = {8},
  pages = {1597--1606},
  doi = {10.1109/TMI.2017.2665165}
}

@misc{typesafejevdocs,
  author = {{TypeSafe}},
  title = {{Jev}: Introduction},
  howpublished = {Online technical documentation},
  url = {https://docs.typesafe.ai/introduction},
  note = {Accessed: Dec. 10, 2026}
}

@article{sikha2025uncertainty,
  author = {Sikha, O. K. and Riera-Mar{\'i}n, Meritxell and Galdran, Adrian and Garc{\'i}a L{\'o}pez, Javier and Rodr{\'i}guez-Comas, J{\'u}lia and Piella, Gemma and Gonz{\'a}lez Ballester, Miguel A.},
  title = {Uncertainty-aware segmentation quality prediction via deep learning {Bayesian} modeling: Comprehensive evaluation and interpretation on skin cancer and liver segmentation},
  journal = {Computerized Medical Imaging and Graphics},
  year = {2025},
  volume = {123},
  pages = {102547},
  doi = {10.1016/j.compmedimag.2025.102547},
  url = {https://doi.org/10.1016/j.compmedimag.2025.102547}
}

@inproceedings{lennartz2026quality,
  author = {Lennartz, Jonathan and Schultz, Thomas},
  title = {Quality Control for Medical Image Segmentation Under Domain Shift With Heteroscedastic Regression},
  booktitle = {2026 IEEE International Symposium on Biomedical Imaging (ISBI)},
  year = {2026},
  pages = {1--5},
  doi = {10.1109/ISBI61048.2026.11515947},
  url = {https://doi.org/10.1109/ISBI61048.2026.11515947}
}

@article{ye2023oimhs,
  author = {Ye, Xin and He, Shucheng and Zhong, Xiaxing and Yu, Jiafeng and Yang, Shangchao and Shen, Yingjiao and Chen, Yiqi and Wang, Yaqi and Huang, Xingru and Shen, Lijun},
  title = {{OIMHS}: An Optical Coherence Tomography Image Dataset Based on Macular Hole Manual Segmentation},
  journal = {Scientific Data},
  year = {2023},
  volume = {10},
  pages = {769},
  doi = {10.1038/s41597-023-02675-1},
  url = {https://www.nature.com/articles/s41597-023-02675-1}
}
\end{document}